\documentclass[unnumsec,webpdf,contemporary,large]{oup-authoring-template}
\usepackage{amsmath}
\usepackage{booktabs}
\usepackage{listings}
\usepackage{xcolor}

\makeatletter
\def\ps@opening{%
  \let\@oddhead\@empty\let\@evenhead\@empty
  \def\@oddfoot{\hfil\sffamily\thepage\hfil}\let\@evenfoot\@oddfoot}
\def\ps@headings{%
  \let\@oddhead\@empty\let\@evenhead\@empty
  \def\@oddfoot{\hfil\sffamily\thepage\hfil}\let\@evenfoot\@oddfoot}
\makeatother

\graphicspath{{figures/}}

\theoremstyle{thmstyleone}

\theoremstyle{thmstyletwo}

\theoremstyle{thmstylethree}

\begin{document}

\firstpage{1}

\title[Evolutionary Neuro-Fluid Morphogenesis]{Evolutionary Neuro-Fluid Morphogenesis: A Differentiable Agent-Based Framework for Open-Ended Behavioral Adaptation in Mass-Conserving Cellular Automata}

\author[1,\dag]{Karthik R\,\ORCID{0009-0001-7253-5288}}

\address[1]{%
  \orgdiv{Department of Biotechnology },
  \orgname{Indian Institute of Technology Madras},
  \orgaddress{\street{Chennai}, \postcode{600036}, \state{Tamil Nadu}, \country{India}}
}

\corresp[\dag]{\makebox[\textwidth][c]{Corresponding author.
\href{mailto:bs22b022@smail.iitm.ac.in}{bs22b022@smail.iitm.ac.in};
ORCID: \href{https://orcid.org/0009-0001-7253-5288}{0009-0001-7253-5288}}}

\abstract{%
Natural self-organising systems exhibit dynamic morphologies and adaptive behaviours that emerge from local interaction rules. Flow-Lenia, a mass-conserving continuous cellular automaton (CA), produces stable self-localising patterns (SLPs) capable of directional locomotion. However, the behaviour of these patterns is fixed by their update-rule parameters: they do not sense their environment, cannot be distinguished from one another as individuals, and do not respond to resources. This study examines whether multicellular-like mass clusters can maintain morphological stability while acquiring resource-driven behaviours such as directed locomotion and foraging.\\
We present Evolutionary Neuro-Fluid Morphogenesis, a framework that embeds a distributed sensorimotor \textit{brain} into the Flow-Lenia model. Each grid cell carries a single-layer neural network that reads local Sobel gradients and modulates the local growth parameters at every step. The framework comprises (i) a streaming simulation pipeline that bounds GPU memory independently of simulation length; (ii) an object-oriented \texttt{OrganismTracker} that establishes agent individuality through connected-component analysis with gap tolerance; (iii) a toroidal environment with Periodic Boundary Conditions (PBC) implemented through wrap-padded Sobel filters; (iv) a food-gradient environment in which the brain weights are optimised with an Evolution Strategy (ES); and (v) a multi-agent ecology with spatially heterogeneous brains ($W_{grid}$) that mutate online. An evolved brain increased the centre-of-mass displacement of a test pattern over 750 steps from 37.1 to 116.6 pixels within 20 generations. In the foraging task, the ES increased the best final organism mass from 1917 to 2834 units in eight generations, which corresponds to absorption of approximately 60\% of the available food in 300 steps. In the ecology, organisms underwent spontaneous fission and formed pseudopod-like protrusions towards food, although neither behaviour was specified in the update rule. The combined mass of organisms and food is conserved throughout.\\
\textbf{Availability:} All code files, supplementary tracking videos and other material are publicly available at \url{https://github.com/Karthik0042/Neuro-Fluid-Morphogenesis}. No external biological datasets are used.
}

\keywords{cellular automata, Flow-Lenia, self-organisation, artificial life, neuro-evolution, open-ended evolution, JAX, mass conservation}

\keywords[Abbreviations]{CA: Cellular Automaton; SLP: Self-Localising Pattern; ES: Evolution Strategy; RT: Reintegration Tracking; PBC: Periodic Boundary Conditions; CoM: Centre of Mass}

\maketitle

\section{Introduction}

Living systems display self-organisation at many scales, from bacterial colonies that coordinate collective behaviour to multicellular organisms whose morphology adapts to the environment in which they develop. These phenomena have motivated computational models in Artificial Life (ALife), in particular cellular automata (CAs), in which global complexity arises from local interaction rules \cite{LANGTON1986120}. The mathematical basis for this type of pattern formation was established by Turing in 1952, who showed that a system of reacting and diffusing chemical species can break spatial symmetry and generate stable patterns from a nearly homogeneous initial state \cite{turing1952chemical}.

Experimental support for this idea came from chemistry. Belousov reported a reaction in which the oxidation state of the solution oscillated periodically in time, producing regular, repeating patterns without external forcing \cite{belousov1959periodic}. These experiments showed that sustained rhythms can arise spontaneously in a closed chemical system, which contradicted the prevailing assumption that such systems necessarily decay monotonically towards equilibrium.

\subsection{Defining Cellular Automata}

Simulating such self-organising systems required a formalism in which local rules could be specified and iterated mathematically, and cellular automata provided this formalism. A cellular automaton consists of a lattice of cells whose states are updated synchronously according to a fixed rule that depends only on the state of each cell and the states of its neighbours \cite{vonneumann1966}. Von Neumann introduced this framework to study self-reproduction, and it has since become a standard substrate for studying emergent behaviour.

In ALife research, locality is regarded as essential for genuine emergence. Systems that rely on a global controller or on non-local communication are generally not considered CAs in the strict sense, because global organisation in such systems need not arise from local interactions \cite{LANGTON1986120}.

Lenia extended the CA framework to continuous space, continuous states and continuous time, while preserving locality through convolution with smooth kernels of finite radius followed by a pointwise growth function \cite{chan2019lenia}. Lenia supports a large variety of SLPs with gliding, rotating and oscillating behaviours. However, Lenia does not conserve mass, so that patterns can either dissipate or grow without bound.

Flow-Lenia addressed this limitation by introducing mass conservation \cite{plantec2023flow}. In Flow-Lenia, the growth field defines a flow along which mass is transported, so that the total mass is constant and stable SLPs emerge in a much larger fraction of the parameter space. Flow-Lenia also allows update-rule parameters to be stored locally and advected with the mass, so that patterns governed by different rules can coexist in one simulation \cite{plantec2023flow}.

In this work, a simple distributed neural \textit{brain} is integrated into the Flow-Lenia architecture without altering the CA principles on which it is based. The brain weights ($W_{grid}$) are embedded in space, and the sensory inputs, namely gradients of the body contour and of an external food field, are computed by local Sobel convolutions. Locality is therefore maintained, and any global behaviour, such as foraging, must arise from decisions made at the scale of individual cells.

\subsection{Broader ALife Context}

The combination of simulated physics with neural control has a long history in ALife. Sims evolved virtual creatures whose bodies and neural controllers were optimised jointly with genetic algorithms in a physics simulation, and these creatures acquired walking, swimming and competitive behaviours \cite{sims1994evolving}. Digital ecosystems such as PolyWorld \cite{yaeger1994polyworld} and, more recently, BioSim4 \cite{miller2022biosim4} simulate populations of agents that coexist, search for food, avoid predators and evolve over generations. In these systems, however, the agent is a predefined discrete entity, and its body is not an emergent pattern of the underlying dynamics.

Neural cellular automata take a different approach. Instead of designing the update rule by hand, a small neural network shared by all cells is trained by gradient descent to grow a target pattern, such as a digit or an image, from a single seed \cite{mordvintsev2020growing}. This approach shares the central idea of the present work, namely that the cells themselves learn useful behaviours. However, neural CAs have mainly been applied to static target patterns rather than to agents that move and interact in a changing environment.

Research on Flow-Lenia has been led by the FLOWERS group at Inria. Building on Chan's original Lenia system \cite{chan2019lenia}, the group introduced mass conservation to obtain Flow-Lenia and used evolution strategies to optimise SLPs for directed motion \cite{plantec2023flow}. More recently, the group used a curiosity-driven AI scientist to discover diverse ecosystem dynamics in large Flow-Lenia worlds \cite{michel2025flowlenia}.

The creatures obtained in these studies exhibit pulsing, gliding and even flocking behaviours. However, their behaviour is determined entirely by fixed rule parameters, and they have no mechanism for sensing food, hazards or other agents during the simulation. This \textit{open-loop} design is sufficient for basic locomotion, but it is limited in ecological settings in which agents must respond to changing resources.

Existing approaches to this problem have limitations. Evolution strategies can find parameters that produce effective movement, but each candidate requires a complete simulation and no adaptation occurs during the simulation itself \cite{plantec2023flow}. Standard reinforcement learning, in contrast, typically gives the agent access to the full state of the world through a central controller, which violates the locality of the CA.

The approach presented here addresses both limitations. Every cell carries its own small neural network, without hidden layers, that receives information only from its local neighbourhood through Sobel filters for edges and gradients. These per-cell brains can produce responses such as \textit{move towards food} during the simulation, while the physics and mass conservation of Flow-Lenia remain unchanged.

Table~\ref{tab:alife-comparison} summarises the main distinctions between representative ALife models.

\begin{table}[h]
\centering
\caption{Comparison of ALife frameworks}
\label{tab:alife-comparison}
\begin{tabular}{lcccc}
\toprule
Framework & Local Rules & Mass Cons. & Neural & Multi-Agent \\
\midrule
Conway Game of Life & \checkmark & -- & -- & -- \\
Lenia & \checkmark & -- & -- & \checkmark \\
Flow-Lenia & \checkmark & \checkmark & -- & \checkmark \\
Neural CA & \checkmark & -- & \checkmark & -- \\
BioSim4 & -- & -- & \checkmark & \checkmark \\
\textbf{Neuro-Fluid (this work)} & \checkmark & \checkmark & \checkmark & \checkmark \\
\bottomrule
\end{tabular}
\end{table}

The framework therefore combines continuous, mass-conserving CA physics with distributed neuroevolution, which allows environment-coupled morphogenesis to be studied within a single local model.

\subsection{Problem Statement and Objectives}

Although Flow-Lenia achieves mass conservation and stable morphologies, it remains limited as a model of open-ended artificial life. Three specific gaps in the existing work were identified and are addressed in this study.

\begin{enumerate}
  \item \textbf{Open-loop, static behaviours:} Current Flow-Lenia agents have no information about their surroundings. They follow locomotion trajectories that are fixed by their initial parameters and have no adaptive steering, sensorimotor feedback or behavioural plasticity.
  \item \textbf{Lack of algorithmic individuality:} Traditional CAs, including the current Flow-Lenia model, treat the world as a single continuous field. When a mass cluster splits or merges, the resulting entities are not identified, so that individual lifespans, lineages and localised mutations cannot be tracked.
  \item \textbf{Absence of ecological dynamics:} Biological evolution is driven by environmental pressure. Existing continuous CAs lack interactive, resource-constrained environments in which survival depends on behaviour and which could therefore drive the evolutionary search for well-adapted organisms.
\end{enumerate}

To bridge the gap between morphogenetic stability and open-ended agency, the following objectives were defined.

\begin{itemize}
  \item \textbf{Objective 1: Neuro-fluid morphogenesis.} A differentiable single-layer neural network (\textit{brain}) is embedded directly in the continuous CA substrate. The brain processes local sensory gradients of body mass and food through Sobel filters and modulates the growth kernels at every step, which enables directed, closed-loop locomotion and more dynamic phenotypes.
  \item \textbf{Objective 2: Algorithmic individuality.} An object-oriented \texttt{OrganismTracker} is developed. Using connected-component analysis with gap tolerance and mass thresholds, the tracker identifies, counts and follows distinct mass clusters as individual organisms.
  \item \textbf{Objective 3: Resource-driven optimisation.} A continuous toroidal environment with wrap-padded Periodic Boundary Conditions is constructed and populated with a consumable food field. The brain weights are optimised with an Evolution Strategy (ES) so that the agents acquire efficient foraging and engulfment behaviour.
  \item \textbf{Objective 4: Spatial multi-agent coevolution.} The framework is extended to a multi-agent ecology by distributing the brain weights over a spatial grid ($W_{grid}$). Distinct organisms thereby carry distinct \textit{genotypes} that undergo online mutation during the simulation, according to whether the organism persists, without interrupting the simulation.
\end{itemize}

\section{Materials and Methods}

\subsection{Baseline System: Flow-Lenia}

Flow-Lenia \cite{plantec2023flow} extends continuous cellular automata by separating the computation of growth signals from the movement of mass. It evolves a continuous density field $\mathbf{A} \in [0,1]^{S_X \times S_Y \times C}$ through a two-stage process in which growth signals are computed first and mass is then transported according to those signals. Lenia adds the growth signal directly to the state, which does not conserve mass. In Flow-Lenia, mass is only moved, so that the total mass $\int\!\!\int A\,dx\,dy$ remains constant.

\subsubsection{\textit{\normalsize Continuous Kernels and Potentials}}

At each time step, the grid is processed by $n_k$ smooth convolution kernels. Each kernel $K_k$ is defined by four genomic parameters $(r, b, w, a)$ that specify a set of concentric sensing rings. Kernel $k$ is applied to channel $c_0[k]$ and produces the potential field $U_k$:

\begin{equation}
    U_k = K_k * \mathbf{A}_{c_0[k]}
\end{equation}

This potential is passed through a bell-shaped growth function with mean $m_k$, width $s_k$ and height $h_k$:
\begin{equation}
  G(U_k;\,m_k, s_k, h_k) = \left[ 2\exp\!\left(-\frac{(U_k-m_k)^2}{2s_k^2}\right) - 1 \right] h_k
  \label{eq:growth}
\end{equation}

The outputs $G(U_k)$ of all kernels that target channel $c$ are summed to give the potential $U_c$ of that channel.

\subsubsection{\textit{\normalsize The Advection Field}}

Flow-Lenia converts these potentials into movement using two Sobel gradients. The gradient $\nabla U$ attracts mass towards regions of high growth, and the gradient $\nabla \mathbf{A}_{total}$ of the total mass repels mass from crowded regions.

A capacity term $\alpha$, controlled by the threshold $\theta_A$, prevents unbounded accumulation of mass:
\begin{equation}
    \alpha = \min\left( \left(\frac{\sum_c \mathbf{A}_c}{\theta_A}\right)^2 , 1 \right)
\end{equation}

The final flow field interpolates between attraction and repulsion according to the local density:
\begin{equation}
    \mathbf{F} = \nabla U (1 - \alpha) - \nabla \mathbf{A}_{total} (\alpha)
\end{equation}
At low density, mass follows the potential gradient; as the density approaches $\theta_A$, the repulsive term dominates.

\subsubsection{\textit{\normalsize Reintegration Tracking (RT)}}

Mass is moved without loss by Reintegration Tracking. For each pixel at position $\mathbf{p}_{x,y}$, a target location is computed as
\begin{equation}
    \mu(x,y) = \mathbf{p}_{x,y} + \text{clip}(\delta t \cdot \mathbf{F}_{x,y},\\, -v_{max},\\, v_{max})
\end{equation}

Rather than moving the entire content of a pixel to a single destination, RT treats each pixel as a continuous square distribution of size $\sigma$ centred on its target location. The overlap between this square and each neighbouring grid cell is computed exactly, and the corresponding fraction of the mass is assigned to that cell.

Because these fractions sum to one for every source pixel, mass is redistributed without being created or destroyed. Grid artefacts therefore cannot change the total mass, and patterns can move for arbitrarily long times without dissolving \cite{plantec2023flow}.

\subsubsection{Simulation Parameters and Configuration}

All neuro-fluid and evolutionary experiments were initialised with the configuration listed in Table~\ref{tab:sim_params}, which specifies the continuous grid, the growth kernels, the displacement limits and the random seed used for initialisation. The same parameter set can be used to reproduce the results presented in this paper.

\begin{table}[h]
\centering
\caption{Core hyperparameters and system configuration for the Neuro-Fluid Flow-Lenia simulations.}
\label{tab:sim_params}
\begin{tabular}{lc}
\toprule
Parameter & Value \\
\midrule
Grid Size ($S_X \times S_Y$) & $256 \times 256$ \\
Channels ($C$) & 2 \\
Kernels ($n_k$) & 5 \\
Time Step ($\delta t$) & 0.2 \\
Capacity Threshold ($\theta_A$) & 2.0 \\
Flow Bound ($dd$) & 5 \\
Flow Variance ($\sigma$) & 0.65 \\
Mixing Rule & \texttt{stoch} \\
Initialisation Seed & 777 \\
\bottomrule
\end{tabular}
\end{table}

\subsubsection*{\textit{\normalsize Parameter Descriptions}}

The grid size ($S_X \times S_Y$) defines the dimensions of the continuous CA landscape, and the number of channels ($C$) is the number of independent mass fields. The number of kernels ($n_k$) is the number of continuous convolution kernels that govern growth and interaction. The time step ($\delta t$) is the integration step of the growth--advection solver, and the capacity threshold ($\theta_A$) is the density at which repulsion begins to dominate, which prevents unbounded accumulation of mass.

The flow bound ($dd$) is the maximum distance, in pixels, that mass can move in a single time step; it prevents numerical instability caused by excessively fast flows. The flow variance ($\sigma$) controls the spread of the RT distribution. Larger values distribute moving mass over a wider area, which acts as a form of diffusion and smooths structural boundaries.

The mixing rule determines how the embedded parameters are combined when mass from different organisms enters the same pixel. The \texttt{stoch} rule, used here, selects the parameters of one source at random with probability proportional to its mass contribution, which preserves discrete identities. The alternative rules are \texttt{avg}, which averages the incoming parameters; \texttt{softmax}, which favours the largest incoming mass; and \texttt{stoch\_gene\_wise}, which samples each parameter channel independently, analogous to genetic crossover. Finally, the initialisation seed fixes the random number generator so that the initial positions and the randomly sampled update rules are exactly reproducible.

\subsection{Pipeline Optimisation and Memory Efficiency}

The original Flow-Lenia implementation executes simulation rollouts with \texttt{jax.lax.scan}, which stores all $T$ frames in GPU memory simultaneously. For extended simulations (e.g., $T = 1\,000$, $S_X=S_Y=256$, $C=2$, with embedded parameter maps), this $O(T)$ space complexity exceeded the available GPU memory and caused out-of-memory (OOM) errors. To enable long, open-ended simulations, three memory and pipeline optimisations were implemented.

\subsubsection*{\textit{1. Single-Step JIT Compilation}}
In the original implementation, Just-In-Time (JIT) compilation was applied to the entire rollout function, so that JAX recompiled the XLA graph every time the number of steps $T$ changed. Instead, \texttt{jax.jit} was applied only to the single-step function \texttt{step\_fn}. Because the shapes and data types of the tensors are constant from one step to the next, the compiled function is reused for every iteration without recompilation.

\textbf{Before:}
\begin{lstlisting}[language=Python]
# JIT compiles the entire loop, requiring recompilation if 'steps' changes
@partial(jax.jit, static_argnums=(2,))
def rollout(params, init_state, steps):
    # ... inner loop logic ...
\end{lstlisting}

\textbf{After:}
\begin{lstlisting}[language=Python]
# JIT compiles only the physics step, completely independent of simulation length
step_fn_compiled = jax.jit(lenia.step_fn)
\end{lstlisting}

\subsubsection*{\textit{2. Memory-Efficient Streaming Rollout}}
The monolithic \texttt{jax.lax.scan} was replaced with a Python-level streaming loop. Instead of accumulating the entire trajectory on the device, the simulation processes one step at a time and streams each frame to the CPU. This reduces peak GPU memory from $O(T)$ to $O(1)$, so that memory use is bounded by a single frame regardless of simulation length.

\textbf{Before:}
\begin{lstlisting}[language=Python]
# Allocates a massive array of shape [steps, SX, SY, C] on the GPU
return jax.lax.scan(scan_step, (init_state, params), None, length=steps)
\end{lstlisting}

\textbf{After:}
\begin{lstlisting}[language=Python]
# O(1) memory: overwrites the state array in a Python loop step-by-step
for i in range(T):
    current_state = step_fn_compiled(current_state, c_params)
\end{lstlisting}

\subsubsection*{\textit{3. Asynchronous Dispatch Control}}
JAX executes operations asynchronously, so that a Python loop can enqueue thousands of unevaluated operations on the GPU and eventually cause OOM errors, even when the trajectory itself is not stored. Synchronisation with \texttt{jax.block\_until\_ready()} was therefore enforced before each frame was copied to the CPU, which keeps the dispatch queue bounded.

\textbf{Before:}
\begin{lstlisting}[language=Python]
# Futures pile up in the background queue, risking OOM for large T
frame = np.array(current_state.A) 
\end{lstlisting}

\textbf{After:}
\begin{lstlisting}[language=Python]
# Forces GPU to finish the computation before pulling to CPU memory
frame = np.array(jax.block_until_ready(current_state.A))
\end{lstlisting}

Together, these changes reduced computational overhead and memory consumption sufficiently to run long Flow-Lenia simulations and to develop the neuro-fluid extensions described below.

\subsection{Neuro-Fluid Pipeline}

In the baseline model, the simulation evolves without any feedback from the state of the organism to its rules. In the neuro-fluid pipeline, each organism can adjust its own local rules through a mechanism referred to here as the \textbf{protobrain algorithm}. The protobrain is a single-layer neural network, defined by a weight matrix $\mathbf{W}$, that is evaluated independently at every cell of the grid.

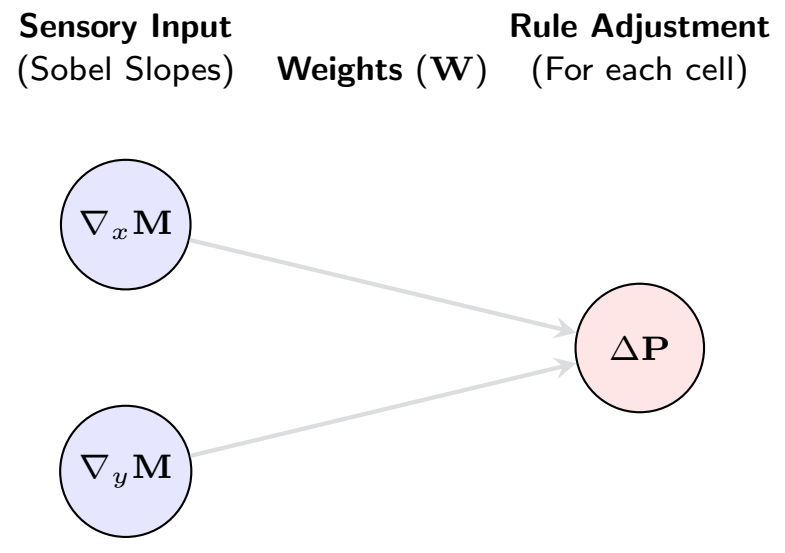
\begin{figure}[H]
\centering
\begin{tikzpicture}[x=2cm, y=1.2cm, >=stealth, scale=0.85, transform shape]
  \node[circle, draw, minimum size=1cm, fill=blue!10] (I1) at (0, 0.8) {$\nabla_x \mathbf{M}$};
  \node[circle, draw, minimum size=1cm, fill=blue!10] (I2) at (0, -0.8) {$\nabla_y \mathbf{M}$};
  
  \node[circle, draw, minimum size=1cm, fill=red!10, align=center] (O1) at (2, 0) {$\Delta \mathbf{P}$};
  
  \draw[->, gray, thick] (I1) -- (O1);
  \draw[->, gray, thick] (I2) -- (O1);
      
  \node[align=center, above] at (0, 1.6) {\textbf{Sensory Input} \\ (Sobel Slopes)};
  \node[align=center, above] at (2, 1.6) {\textbf{Rule Adjustment} \\ (For each cell)};
  \node[align=center, above] at (1, 1.6) {\textbf{Weights} ($\mathbf{W}$)};
  
\end{tikzpicture}
\caption{The Protobrain Architecture: This acts as the actual point-wise neural network for the agents. For simplicity, the output is shown as a single node ($\Delta \mathbf{P}$), which represents the unique parameter adjustments calculated independently for every single cell in the grid based on its local spatial slopes.}
\label{fig:protobrain_nn}
\end{figure}

To make decisions, the protobrain requires information about the shape of the organism's body. This information is provided by the spatial gradients of the mass ($\nabla\mathbf{A}$), computed with a Sobel filter. The Sobel filter is a standard edge-detection operator that estimates horizontal and vertical slopes, and here it indicates in which direction the organism's mass extends at each cell (Fig.~\ref{fig:protobrain_nn}).

The protobrain uses these slopes to adjust the base rules ($\mathbf{P}_{\text{base}}$). The adjusted, phenotypic rules ($\mathbf{P}_{\text{pheno}}$) are computed as
\begin{equation}
  \mathbf{P}_{\text{pheno}}(x, y) = \mathrm{clip}\left(
    \mathbf{P}_{\text{base}}(x, y) + 
    \alpha \tanh\left( \sum_{i=1}^{2C} \nabla\mathbf{A}_i(x, y) \mathbf{W}_{i} \right),\; 0,\, 1 
  \right),
  \label{eq:brain}
\end{equation}
where $\alpha = 0.15$ limits the magnitude of the adjustment that the brain can apply. This bound prevents the brain from changing the rules enough to disrupt the organism within a single step. The adjusted rules are used only for the current step, whereas the base rules are carried with the mass and preserved, as summarised in Algorithm~\ref{alg:neurostep}.

\begin{algorithm}[H]
\caption{The Protobrain Algorithm}
\label{alg:neurostep}
\begin{algorithmic}[1]
\Require State $\mathbf{A}$, base rules $\mathbf{P}_{\text{base}}$, brain weights $\mathbf{W}$
\State $\mathbf{M} \gets \sum_{c=1}^C \mathbf{A}_c$ \Comment{Total mass}
\State $\nabla \mathbf{M} \gets \mathbf{M} \circledast \mathbf{K}_{\text{Sobel}}$ \Comment{Horizontal and vertical Sobel gradients}
\State $\mathbf{P}_{\text{pheno}} \gets \mathrm{clip}\left(\mathbf{P}_{\text{base}} + \alpha \tanh(\nabla \mathbf{M} \cdot \mathbf{W}),\, 0,\, 1\right)$ \Comment{Brain modulation of the local rules}
\State $\mathbf{U} \gets \mathcal{G}(\mathbf{A} \circledast \mathbf{K}_{\text{Lenia}} ;\, \mathbf{P}_{\text{pheno}})$ \Comment{Growth field}
\State $\mathcal{F} \gets \nabla \mathbf{U} \odot (1 - \mathbf{A}^2) - \nabla \mathbf{M} \odot \mathbf{A}^2$ \Comment{Flow field}
\State $\mathbf{A}_{t+1} \gets \text{Reintegration}(\mathbf{A}, \mathcal{F})$ \Comment{Mass transport by reintegration tracking}
\State \textbf{return} $\mathbf{A}_{t+1}, \mathbf{P}_{\text{base}}$ \Comment{Base rules are preserved}
\end{algorithmic}
\end{algorithm}

Standard neural-network training by backpropagation through time requires memory proportional to the length of the simulation, which is prohibitive for long rollouts. The protobrain weights were therefore optimised with an Evolution Strategy, a gradient-free method that perturbs the weights and retains perturbations that improve performance.

The objective in this experiment was locomotion. Movement was quantified with the Centre of Mass (CoM) of the organism:
\begin{equation}
  c_x = \frac{\sum x \cdot \mathbf{A}(x,y)}{\sum \mathbf{A}(x,y)}, \quad c_y = \frac{\sum y \cdot \mathbf{A}(x,y)}{\sum \mathbf{A}(x,y)}
\end{equation}

The fitness is the Euclidean distance between the final CoM and the initial CoM. Organisms that disintegrate and lose most of their mass are assigned a fitness of zero. In each generation, a single mutant brain is generated by adding Gaussian noise to the current best weights and is retained only if it travels further (Algorithm~\ref{alg:es_locomotion}). The fitness was evaluated over 120 steps, the mutation scale was 0.2, and optimisation ran for 20 generations. The baseline and the evolved brains were then compared over rollouts of 750 steps.

\begin{algorithm}[H]
\caption{Evolution Strategy for Locomotion}
\label{alg:es_locomotion}
\begin{algorithmic}[1]
\Require Initial random brain $\mathbf{W}^*$, noise scale $\sigma$, number of generations $G$
\State Best Fitness $f^* \gets \mathcal{J}(\mathbf{W}^*)$ \Comment{Fitness of the initial brain}
\For{$g = 1 \dots G$}
    \State $\mathbf{W}_{\text{mutant}} \gets \mathbf{W}^* + \sigma \mathcal{N}(0, \mathbf{I})$ \Comment{Gaussian mutation}
    \State Run the simulation with $\mathbf{W}_{\text{mutant}}$ for $T$ steps
    \State Compute the CoM displacement $f_{\text{mutant}}$
    \If{$f_{\text{mutant}} > f^*$} \Comment{Accept only improvements}
        \State $\mathbf{W}^* \gets \mathbf{W}_{\text{mutant}}$ 
        \State $f^* \gets f_{\text{mutant}}$
    \EndIf
\EndFor
\State \textbf{return} $\mathbf{W}^*$ 
\end{algorithmic}
\end{algorithm}

\subsection{Individuality and the Torus World}

A multi-agent ecosystem requires a way to determine where one organism ends and another begins. Because Flow-Lenia is a continuous field of mass, organism identification was formulated as an image-processing problem.

First, a binary mask $\mathbf{B}$ is obtained by thresholding the total mass of the grid ($\mathbf{M}$) at $\tau$. Fluid advection can stretch an organism and open small internal gaps, so a morphological closing operation with a small square structuring element ($S_{gap}$) is applied to reconnect these regions (Algorithm~\ref{alg:ndimage_tracking}).

\begin{algorithm}[H]
\caption{Binary Mapping \& Morphological Tracking (scipy.ndimage)}
\label{alg:ndimage_tracking}
\begin{algorithmic}[1]
\Require Frame $\mathbf{M}$, threshold $\tau$, structuring element $S_{gap}$
\State $\mathbf{B} \gets \mathbf{M} > \tau$ \Comment{Binary mask}
\State $\mathbf{M}_{\text{closed}} \gets (\mathbf{B} \oplus S_{gap}) \ominus S_{gap}$ \Comment{Morphological closing (dilation, then erosion)}
\State $\text{labels}, N_{\text{features}} \gets \text{connected\_components}(\mathbf{M}_{\text{closed}})$ \Comment{Connected-component labelling}
\State \textbf{return} labels, $N_{\text{features}}$
\end{algorithmic}
\end{algorithm}

The connected components are then evaluated individually, and components whose total mass falls below a minimum value are discarded as background noise (Algorithm~\ref{alg:organism_tracker}).

\begin{algorithm}[H]
\caption{General Organism Tracker}
\label{alg:organism_tracker}
\begin{algorithmic}[1]
\Require Frame $\mathbf{M}$, min\_mass $\rho_{min}$
\State $\text{labels}, N \gets \text{Algorithm~\ref{alg:ndimage_tracking}}(\mathbf{M})$ \Comment{Candidate components}
\State $\text{valid\_organisms} \gets \emptyset$
\For{$i = 1 \dots N$} 
    \State $\text{mass}_i \gets \sum \mathbf{M}[\text{labels} == i]$ \Comment{Mass of component $i$}
    \If{$\text{mass}_i \geq \rho_{min}$} \Comment{Discard small fragments}
        \State $\text{valid\_organisms} \gets \text{valid\_organisms} \cup \{i\}$
    \EndIf
\EndFor
\State \textbf{return} valid\_organisms
\end{algorithmic}
\end{algorithm}

The boundaries of the world were also modified. The original simulation used hard walls (zero padding), at which the fluid collided with the edges and dissipated. The world was therefore converted into a torus, in which opposite edges are connected, and the standard Sobel operator was replaced with a periodic version that wraps around the grid (Algorithm~\ref{alg:pbc_sobel}).

\begin{algorithm}[H]
\caption{Periodic Boundary Conditions (Torus Sobel)}
\label{alg:pbc_sobel}
\begin{algorithmic}[1]
\Require Grid $\mathbf{A}$, Sobel kernels $\mathbf{K}_x, \mathbf{K}_y$
\State $\mathbf{A}_{pad} \gets \text{pad}(\mathbf{A}, \text{mode}=\text{'wrap'}, \text{width}=1)$ \Comment{Periodic (wrap) padding}
\State $\nabla_x \mathbf{A} \gets \text{convolve2d}(\mathbf{A}_{pad}, \mathbf{K}_x, \text{mode}=\text{'valid'})$ \Comment{$x$-gradient}
\State $\nabla_y \mathbf{A} \gets \text{convolve2d}(\mathbf{A}_{pad}, \mathbf{K}_y, \text{mode}=\text{'valid'})$ \Comment{$y$-gradient}
\State \textbf{return} $\nabla_x \mathbf{A}, \nabla_y \mathbf{A}$
\end{algorithmic}
\end{algorithm}

\subsection{Finding Food and Evolving to Forage}

A pattern that only moves in a straight line cannot respond to its environment. To give movement an ecological purpose, an external food field $\mathbf{F}$ was introduced. Food is placed in the world as distinct circular patches of high concentration that contain Flow-Lenia mass.

An organism can consume food only where it has accumulated enough local mass over a food patch. During digestion, mass is transferred from the food field to the organism:
\begin{equation}
  \text{Eaten}_{x,y} = \gamma \left( \mathbf{F}_{x,y} \odot I(\mathbf{M}_{x,y} > \rho) \right)
\end{equation}
\begin{equation}
  \mathbf{A}_{t+1} = \mathbf{A}_t + \frac{\text{Eaten}}{C}, \quad \mathbf{F}_{t+1} = \mathbf{F}_t - \text{Eaten}
\end{equation}
Here, $\gamma$ is the digestion rate and $I(\cdot)$ is an indicator function that equals $1$ if the local mass $\mathbf{M}_{x,y}$ exceeds the threshold $\rho$ and $0$ otherwise. An organism must therefore concentrate sufficient mass over a patch in order to consume it. Because mass removed from the food field is added to the organism, the combined mass of organisms and food is conserved.

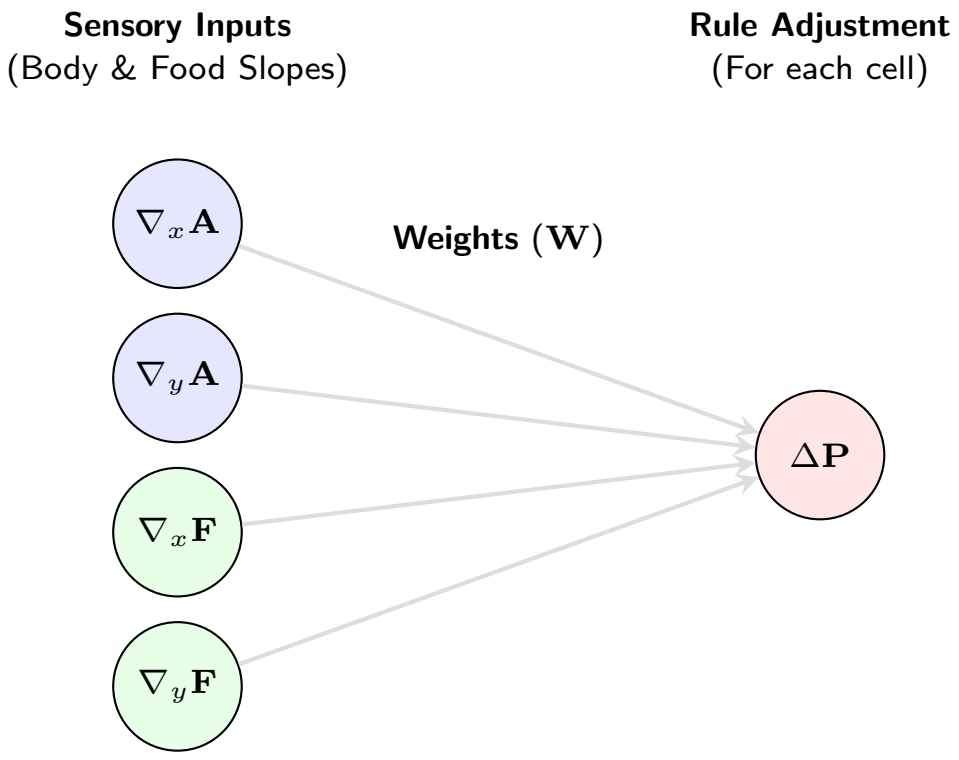
\begin{figure}[H]
\centering
\begin{tikzpicture}[x=2.5cm, y=1.2cm, >=stealth, scale=0.85, transform shape]
  \node[circle, draw, minimum size=1cm, fill=blue!10] (I1) at (0, 1.5) {$\nabla_x \mathbf{A}$};
  \node[circle, draw, minimum size=1cm, fill=blue!10] (I2) at (0, 0.5) {$\nabla_y \mathbf{A}$};
  \node[circle, draw, minimum size=1cm, fill=green!10] (I3) at (0, -0.5) {$\nabla_x \mathbf{F}$};
  \node[circle, draw, minimum size=1cm, fill=green!10] (I4) at (0, -1.5) {$\nabla_y \mathbf{F}$};
  
  \node[circle, draw, minimum size=1cm, fill=red!10, align=center] (O1) at (2, 0) {$\Delta \mathbf{P}$};
  
  \draw[->, gray, thick] (I1) -- (O1);
  \draw[->, gray, thick] (I2) -- (O1);
  \draw[->, gray, thick] (I3) -- (O1);
  \draw[->, gray, thick] (I4) -- (O1);
      
  \node[align=center, above] at (0, 2.3) {\textbf{Sensory Inputs} \\ (Body \& Food Slopes)};
  \node[align=center, above] at (2, 2.3) {\textbf{Rule Adjustment} \\ (For each cell)};
  \node[align=center, above] at (1, 1.2) {\textbf{Weights} ($\mathbf{W}$)};
  
\end{tikzpicture}
\caption{The Upgraded Protobrain Architecture: The point-wise neural network now processes 4 spatial inputs—the gradients of the organism's own body mass alongside the gradients of the external food field. The output $\Delta \mathbf{P}$ dictates the local behavioural parameter shifts.}
\label{fig:protobrain_nn_4input}
\end{figure}

To enable the organism to locate food, the protobrain was extended to a 4-input neural network. In addition to the $x$ and $y$ slopes of its own body ($\nabla \mathbf{A}$), it receives the $x$ and $y$ slopes of the food field ($\nabla \mathbf{F}$), as shown in Fig.~\ref{fig:protobrain_nn_4input} and Algorithm~\ref{alg:foraging_brain}.

\begin{algorithm}[H]
\caption{4-Input Foraging Brain Forward Pass}
\label{alg:foraging_brain}
\begin{algorithmic}[1]
\Require Body mass $\mathbf{A}$, Food field $\mathbf{F}$, Brain Weights $\mathbf{W}$
\State $\nabla_x \mathbf{A}, \nabla_y \mathbf{A} \gets \text{Algorithm~\ref{alg:pbc_sobel}}(\mathbf{A})$ \Comment{Body gradients}
\State $\nabla_x \mathbf{F}, \nabla_y \mathbf{F} \gets \text{Algorithm~\ref{alg:pbc_sobel}}(\mathbf{F})$ \Comment{Food gradients}
\State $\mathbf{v}_{sense} \gets \text{concatenate}([\nabla_x \mathbf{A}, \nabla_y \mathbf{A}, \nabla_x \mathbf{F}, \nabla_y \mathbf{F}], \text{axis}=-1)$ \Comment{4-channel sensory input}
\State $\Delta \mathbf{P} \gets \tanh(\mathbf{v}_{sense} \cdot \mathbf{W}) \times 0.15$ \Comment{Bounded parameter adjustment}
\State $\mathbf{P}_{pheno} \gets \text{clip}(\mathbf{P}_{base} + \Delta \mathbf{P}, 0, 1)$ \Comment{Phenotypic parameters}
\State \textbf{return} $\mathbf{P}_{pheno}$
\end{algorithmic}
\end{algorithm}

The foraging brain was optimised with an Evolution Strategy. No complex reward function was required. Because eating is the only process that adds mass to the organism, and because the Flow-Lenia physics causes unstable shapes to dissipate, the objective function $\mathcal{J}$ was defined simply as the total mass of the organism at the end of the simulation (time $T$):
\begin{equation}
  \mathcal{J}(\mathbf{W}) = \sum_{x,y} \mathbf{A}_{T}(x,y)
\end{equation}
An organism that navigates to food patches and eats grows, whereas an organism that wanders without feeding, or whose body disintegrates, ends the simulation with low mass. The ES therefore maximises the final mass (Algorithm~\ref{alg:es_foraging}). In the implementation, a population of 16 perturbed brains is evaluated in parallel in each generation, and the weights are updated with a fitness-weighted average of the perturbations using the learning rate listed in Table~\ref{tab:es_params}. Optimisation was stopped early once the best fitness had exceeded a fixed mass threshold for three consecutive generations.

\begin{algorithm}[H]
\caption{Evolution Strategy for Foraging Brains}
\label{alg:es_foraging}
\begin{algorithmic}[1]
\Require Initial weights $\mathbf{W}$, population size $n$, noise standard deviation $\sigma$, learning rate $\alpha$, generations $G$, steps $T$
\For{$g = 1 \dots G$}
    \For{$i = 1 \dots n$}  \Comment{Evaluated in parallel}
        \State $\epsilon_i \sim \mathcal{N}(0, \mathbf{I})$
        \State $\mathbf{W}_i \gets \mathbf{W} + \sigma \epsilon_i$ \Comment{Perturbed brain}
        \State $\mathbf{A}_T \gets \text{Simulate}(\mathbf{W}_i, \text{steps}=T)$
        \State $f_i \gets \sum \mathbf{A}_T$ \Comment{Fitness: total final mass}
    \EndFor
    \State $\hat{f}_i \gets (f_i - \bar{f}) / \mathrm{std}(f)$ \Comment{Standardised fitness}
    \State $\mathbf{W} \gets \mathbf{W} + \frac{\alpha}{n\sigma} \sum_{i} \hat{f}_i\, \epsilon_i$ \Comment{Fitness-weighted update}
    \If{$\max_i f_i$ exceeded the mass threshold in three consecutive generations}
        \State \textbf{break} \Comment{Early stopping}
    \EndIf
\EndFor
\State \textbf{return} $\mathbf{W}$
\end{algorithmic}
\end{algorithm}

\subsection{Multi-Agent Ecology and Spatial Brains}

To simulate several organisms interacting on the same grid, the single shared brain was replaced with a spatial brain tensor, $\mathbf{W}_{\text{grid}}$, in which every pixel stores its own set of neural weights. Each organism therefore uses the weights stored at the pixels it occupies.

Instead of offline training, an online spatial evolution mechanism was implemented. Every 100 steps, the tracking algorithm identifies the distinct organisms on the grid. For each organism, the mean of the brain weights over its pixels is computed, a small Gaussian mutation is added, and the result is written to a dilated region around the organism. Weights outside all organisms decay gradually. An organism that persists therefore keeps a slowly mutating brain, fragments that separate from it inherit the brain of the parent, and brains in regions where no organism remains fade away. Selection thus occurs within the continuous simulation itself, because a brain lineage persists only as long as an organism carrying it survives.

\subsection{Implementation Details}

The pipeline was implemented in JAX to take advantage of GPU acceleration. The physics and brain updates were compiled once with \texttt{jax.jit}. Because memory was the main bottleneck, frames were not stored; instead, they were processed and encoded directly to video at 60 frames per second with MoviePy and FFmpeg. Organism tracking was implemented with \texttt{scipy.ndimage}. The framework is written entirely in Python and requires no external biological datasets.

\subsection{Module-Specific Hyperparameters}

With the core substrate configured, the protobrain was introduced to achieve directed locomotion. Additional parameters scale the neural modulation and control the connected-component tracking of distinct organisms (Table~\ref{tab:proto_params}).

\begin{table}[h]
\centering
\caption{Hyperparameters for the Protobrain locomotion and organism tracking modules.}
\label{tab:proto_params}
\begin{tabular}{lc}
\toprule
Parameter & Value \\
\midrule
Brain Modulation Scalar & 0.15 \\
Tracker Activation Threshold & 0.2 \\
Tracker Gap Tolerance (pixels) & 5 \\
Tracker Minimum Mass & 10.0 \\
\bottomrule
\end{tabular}
\end{table}

For the foraging simulations, stationary food patches were introduced into the environment. The brain integrates the resulting sensory information, and the physics is extended to include the digestion of environmental mass (Table~\ref{tab:food_params}).

\begin{table}[h]
\centering
\caption{Hyperparameters governing the Food Environment, Sensory Integration, and Digestion mechanics.}
\label{tab:food_params}
\begin{tabular}{lc}
\toprule
Parameter & Value \\
\midrule
Food Sensory Multiplier & 5.0 \\
Digestion Rate ($\gamma$) & 0.1 \\
Eating Mass Threshold ($\rho$) & 0.8 \\
Initial Food Patches & 12 \\
Food Patch Radius & 8 \\
\bottomrule
\end{tabular}
\end{table}

The neural weights for the foraging task were optimised with the Evolution Strategy parameters listed in Table~\ref{tab:es_params}. Each generation evaluates a population of perturbed brains over an extended time horizon and updates the weights towards higher final mass.

\begin{table}[h]
\centering
\caption{Hyperparameters for the Evolution Strategy (ES) optimisation algorithm.}
\label{tab:es_params}
\begin{tabular}{lc}
\toprule
Parameter & Value \\
\midrule
Population Size ($N$) & 16 \\
Noise Standard Deviation ($\sigma_{ES}$) & 0.1 \\
Learning Rate ($\alpha$) & 0.05 \\
Evaluation Horizon (steps) & 300 \\
Maximum Generations & 20 \\
\bottomrule
\end{tabular}
\end{table}

Finally, the multi-agent ecology simulation used a smaller grid to keep the simulation of many interacting agents computationally tractable. Because brains are spatially embedded and updated online, additional decay and noise parameters govern the transmission of traits to fragments that separate from an organism (Table~\ref{tab:ecology_params}).

\begin{table}[h]
\centering
\caption{Hyperparameters specific to the Multi-Agent Ecology and spatial online evolution.}
\label{tab:ecology_params}
\begin{tabular}{lc}
\toprule
Parameter & Value \\
\midrule
Ecology Grid Size ($S_X \times S_Y$) & $128 \times 128$ \\
Initial Food Patches & 80 \\
Brain Inheritance Decay Rate & 0.95 \\
Online Mutation Noise ($\sigma_{online}$) & 0.02 \\
Brain Mask Dilation (iterations) & 12 \\
Tracker Minimum Mass & 20.0 \\
\bottomrule
\end{tabular}
\end{table}

\section{Results and Discussion}

\subsection{Pipeline Optimisation and Memory Efficiency}

Three limitations of the original pipeline were identified and corrected, with the following effects.

First, with \texttt{jax.lax.scan}, the space complexity was $\mathcal{O}(T \times SX \times SY \times C)$. With the streaming loop, it was reduced to $\mathcal{O}(SX \times SY \times C)$. The time complexity remained $\mathcal{O}(T \times SX \times SY \times K)$ in both cases, because the same operations are performed.

Second, the original compilation cost was $\mathcal{O}(U \times t_{\text{xla}})$, where $U$ is the number of distinct values of $T$ used. After the change, compilation occurs once, at a cost of $\mathcal{O}(1 \times t_{\text{xla}})$. The runtime per step remained $\mathcal{O}(SX \times SY \times K)$.

Third, the original implementation allowed $\mathcal{O}(T)$ pending operations to accumulate before execution. With explicit synchronisation, the queue depth is constant, $\mathcal{O}(1)$.

Together, these changes substantially reduced peak GPU memory (Table~\ref{tab:memory_opt}).

\begin{table}[h]
\centering
\caption{Peak GPU memory before and after optimisation.}
\label{tab:memory_opt}
\begin{tabular}{ll}
\toprule
\textbf{Configuration} & \textbf{Peak Memory (Before $\rightarrow$ After)} \\
\midrule
Flow-Lenia ($256{\times}256$) & $\mathcal{O}(T)$ $\rightarrow$ $\mathcal{O}(1)$ per frame \\
Flow-Lenia ($64{\times}64,\ T=10^4$) & 655 MB $\rightarrow$ $\sim$64 KB \\
Flow-Lenia + Params ($256{\times}256$) & 3.0 GB $\rightarrow$ $\sim$2.0 MB \\
\bottomrule
\end{tabular}
\end{table}

After compilation, a 500-step Lenia simulation completed in 0.10 seconds. The memory released by these changes made the Evolution Strategy and multi-agent experiments feasible.

\subsection{Protobrain and Directional Locomotion}

\begin{figure}[H]
    \centering
    \begin{minipage}{0.48\columnwidth}
        \centering
        \includegraphics[width=\linewidth]{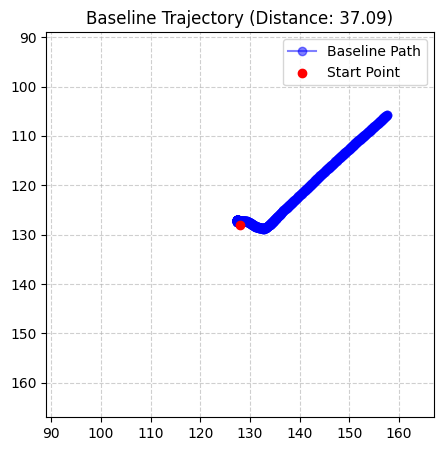}
        {\small (a) Baseline Trajectory}
    \end{minipage}
    \hfill
    \begin{minipage}{0.48\columnwidth}
        \centering
        \includegraphics[width=\linewidth]{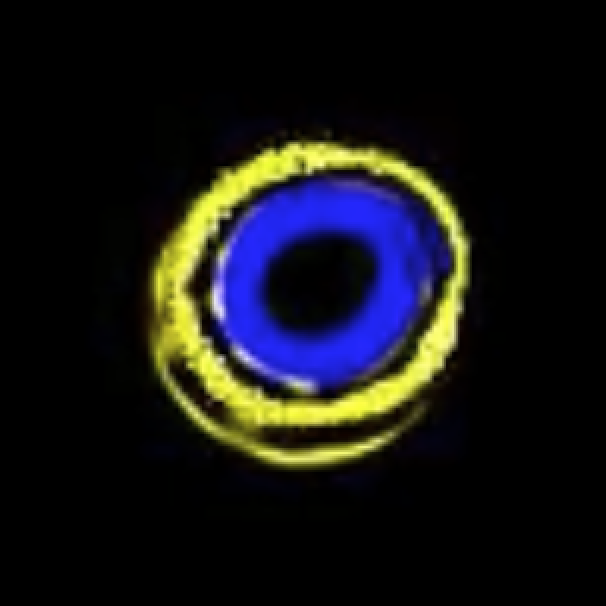}
        {\small (b) Baseline Simulation}
    \end{minipage}

    \vspace{0.5em}

    \begin{minipage}{0.48\columnwidth}
        \centering
        \includegraphics[width=\linewidth]{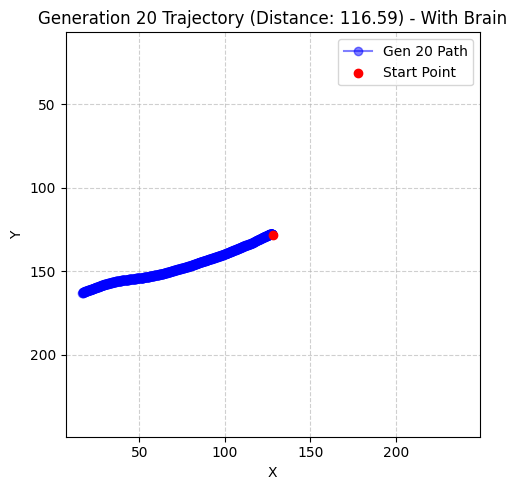}
        {\small (c) Gen 20 Trajectory}
    \end{minipage}
    \hfill
    \begin{minipage}{0.48\columnwidth}
        \centering
        \includegraphics[width=\linewidth]{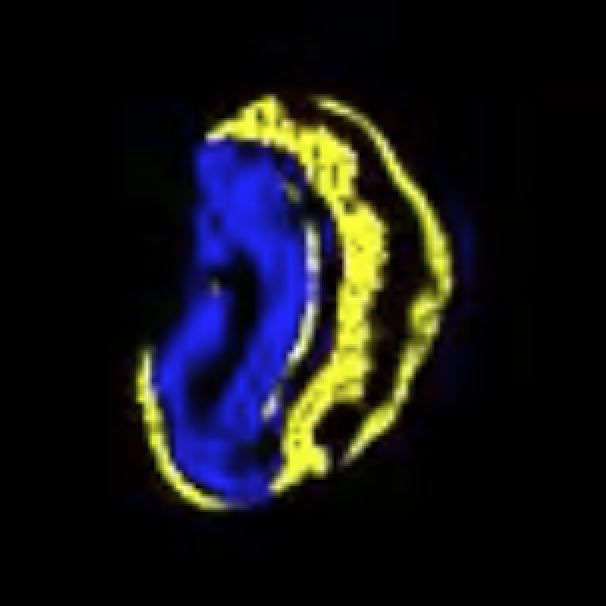}
        {\small (d) Gen 20 Simulation}
    \end{minipage}

    \caption{Baseline (a,b) vs Generation 20 (c,d).}
    \label{fig:baseline_vs_gen20}
\end{figure}

\begin{figure}[H]
    \centering
    \includegraphics[width=0.8\columnwidth]{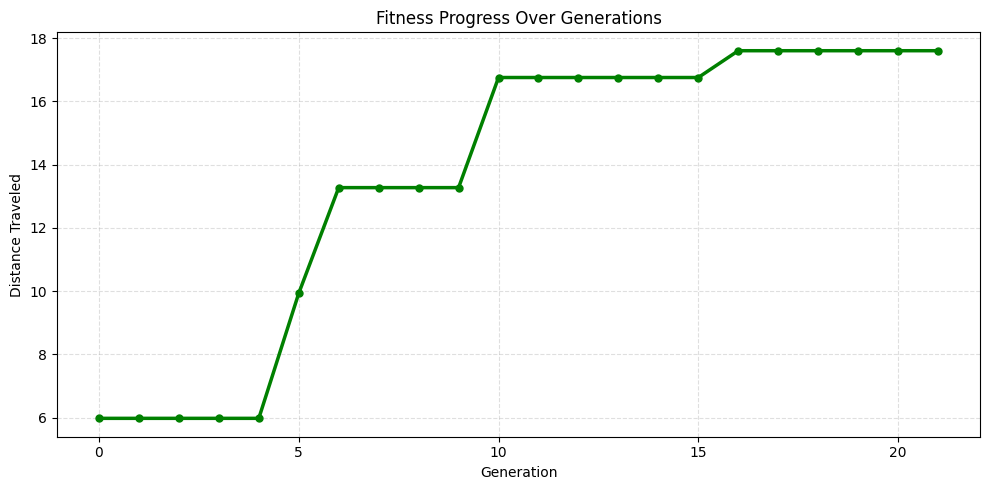}
    \caption{Locomotion evolution trends across generations.}
    \label{fig:locomotion_trends}
\end{figure}

Figure~\ref{fig:baseline_vs_gen20} compares the baseline organism with the organism controlled by the generation-20 brain. Without a brain, the center of mass moved 37.1 pixels in 750 steps; with the evolved brain, it moved 116.6 pixels from the same initial state, a 3.1-fold increase. The evolved organism also changed shape. Its two activation channels separated along the direction of motion, which breaks the symmetry of the pattern and coincides with sustained forward movement. Figure~\ref{fig:locomotion_trends} shows the best fitness between generations. The fitness increased in discrete steps, when mutations were accepted in generations 4, 5, 9 and 15, and did not change after generation 15.

\subsection{Organism Tracking and Periodic Boundary Conditions (PBC)}

\begin{figure}[H]
    \centering
    \includegraphics[width=0.8\columnwidth]{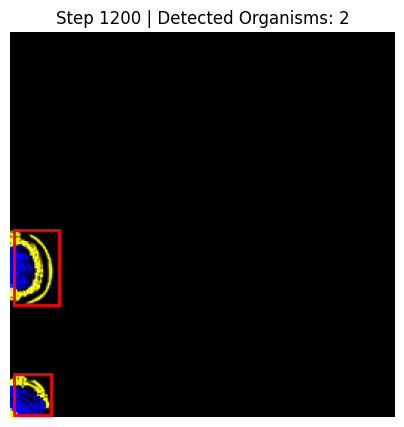}
    \caption{Organism tracking demonstration with bounding box.}
    \label{fig:organism_tracking}
\end{figure}
\begin{figure}[H]
    \centering
    \begin{minipage}{0.48\columnwidth}
        \centering
        \includegraphics[width=\linewidth]{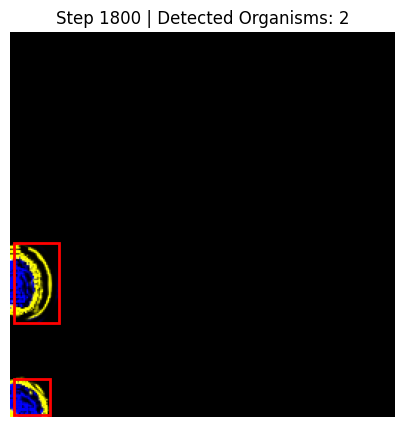}
        {\small (a) Before PBC}
    \end{minipage}
    \hfill
    \begin{minipage}{0.48\columnwidth}
        \centering
        \includegraphics[width=\linewidth]{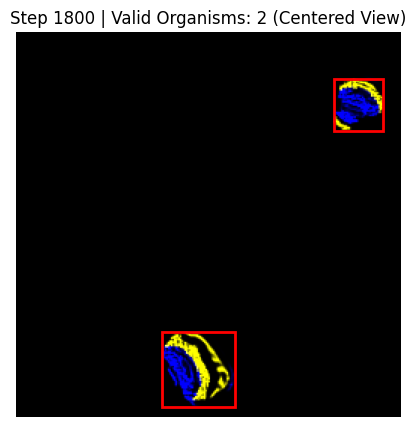}
        {\small (b) After PBC}
    \end{minipage}

    \caption{Comparison of organism behaviour before (a) and after (b) implementing Periodic Boundary Conditions.}
    \label{fig:before_after_pbc}
\end{figure}

Figure~\ref{fig:organism_tracking} shows the tracking system, in which connected-component labeling identifies individual organisms by their mass and each is enclosed in a bounding box. The mass, movement, and behavior of each organism can therefore be recorded separately. Figure~\ref{fig:before_after_pbc} shows the effect of Periodic Boundary Conditions. With zero padding boundaries, organisms that reached the edge of the grid were damaged and lost mass. With periodic boundaries, the same organisms crossed the edge and reappeared on the opposite side without deformation. This property is required for long-term evolution because edge losses would otherwise dominate long simulations.

\subsection{Foraging Optimisation}

\begin{figure}[H]
    \centering
    \begin{minipage}{0.42\columnwidth}
        \centering
        \includegraphics[width=\linewidth]{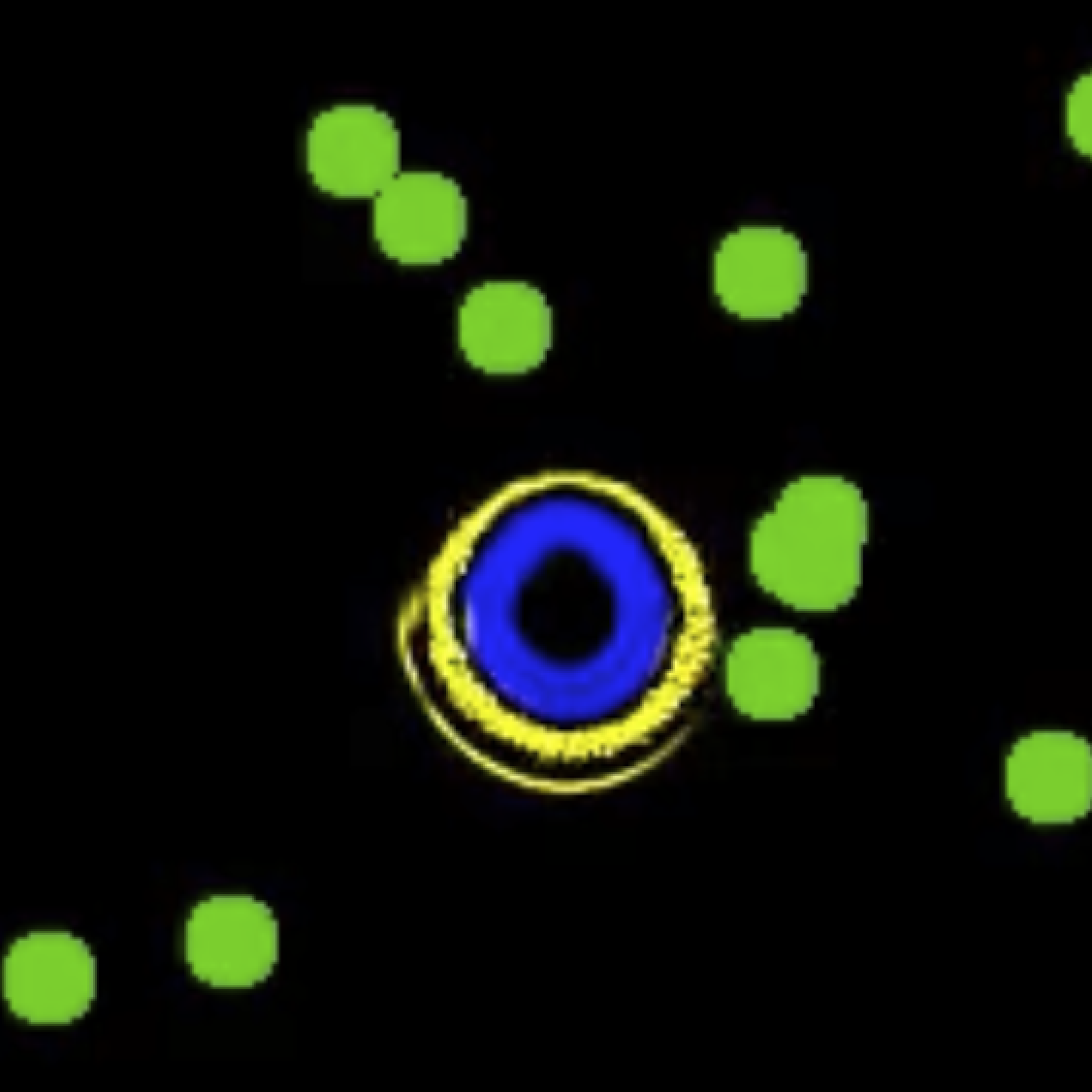}
        {\small (a) Organism before simulation}
    \end{minipage}
    \hfill
    \begin{minipage}{0.42\columnwidth}
        \centering
        \includegraphics[width=\linewidth]{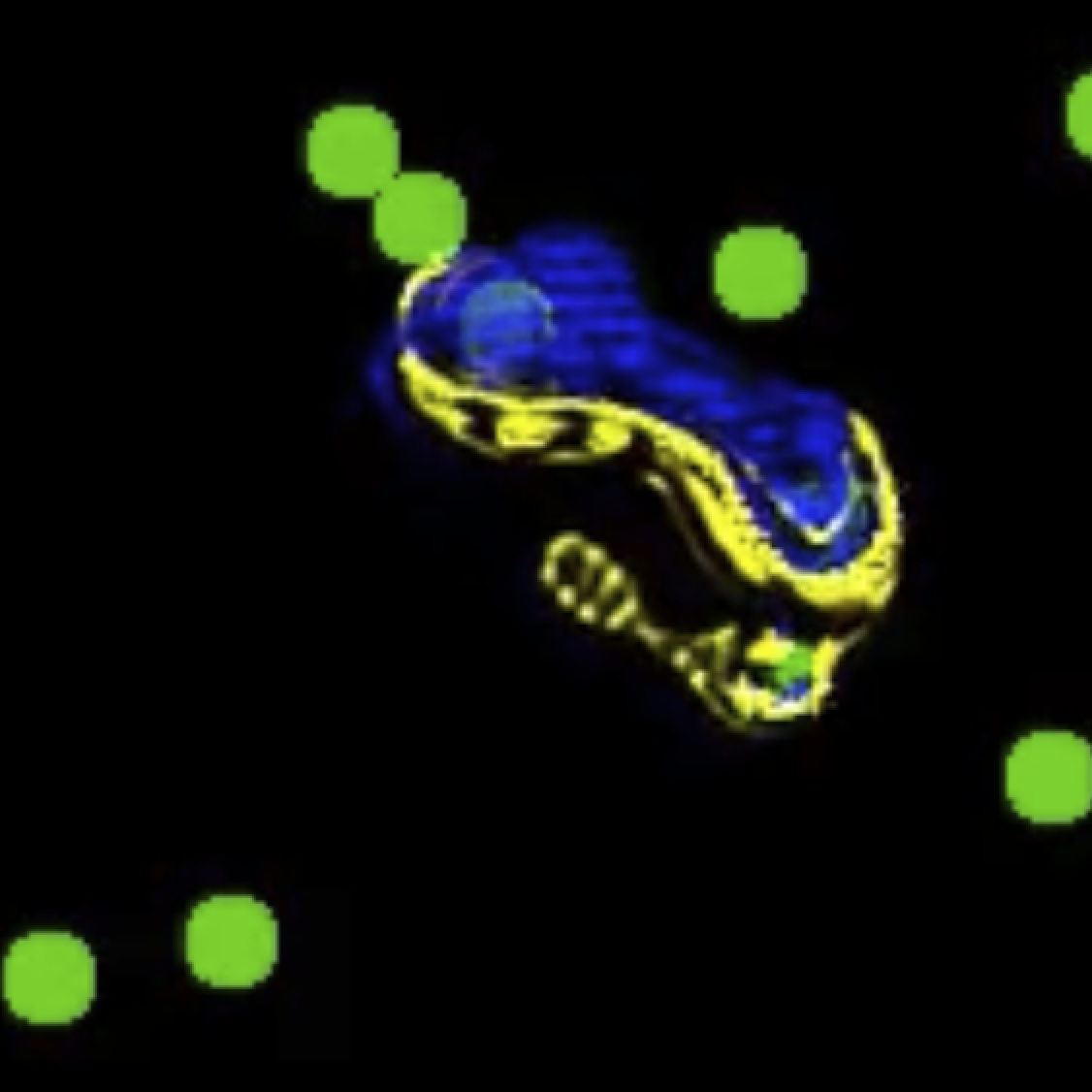}
        {\small (b) Organism after optimisation}
    \end{minipage}

    \caption{Comparison of organism behaviour before (a) and after (b) optimising for foraging.}
    \label{fig:foraging}
\end{figure}

Figure~\ref{fig:foraging} compares the organism before and after foraging optimisation. Without a brain, the organism remained a compact ring next to the food patches. After optimisation, it elongated and extended dense regions of its body towards nearby patches, where it could absorb food. Over eight generations, the best final mass in the population increased from 1917.2 to 2834.4 mass units, and the population mean increased from 1616.9 to 2695.0 units. The organism started with 1595.4 units of mass and the environment contained 2070.0 units of food, so that the best brain absorbed 1239.1 units, approximately 60\% of the available food, within 300 steps.

During this process, the organism also divided spontaneously into several separate entities, which allowed it to feed at different locations simultaneously. This behaviour was not specified in the fitness function, which rewarded only final mass, and arose from the pressure to maximise food intake.

\subsection{Towards Open-Ended Evolution: Dynamical Ecology}

In the final stage, the experiments moved from isolated optimisation tasks to a dynamical ecological environment designed for open-ended evolution. The environment contained consumable food, so that organisms had to forage in order to grow and persist. Because the neural weights are distributed over the grid ($W_{grid}$), each organism carries and updates its own localised brain. Combined with the continuous tracking system, this enables spatial evolution during the simulation, in which organisms mutate and their foraging strategies change without an external genetic algorithm.

During a 10\,000-step run, the mass of the largest tracked organism increased from 371.4 units at step 100 to 640.5 units at step 10\,000. Growth was not monotonic: periods of stable mass alternated with periods of rapid increase. The number of tracked organisms alternated between one and two, and two organisms were present at 20 of the 100 checkpoints at which the tracker was applied.

\begin{figure}[H]
    \centering
    \includegraphics[width=0.6\columnwidth]{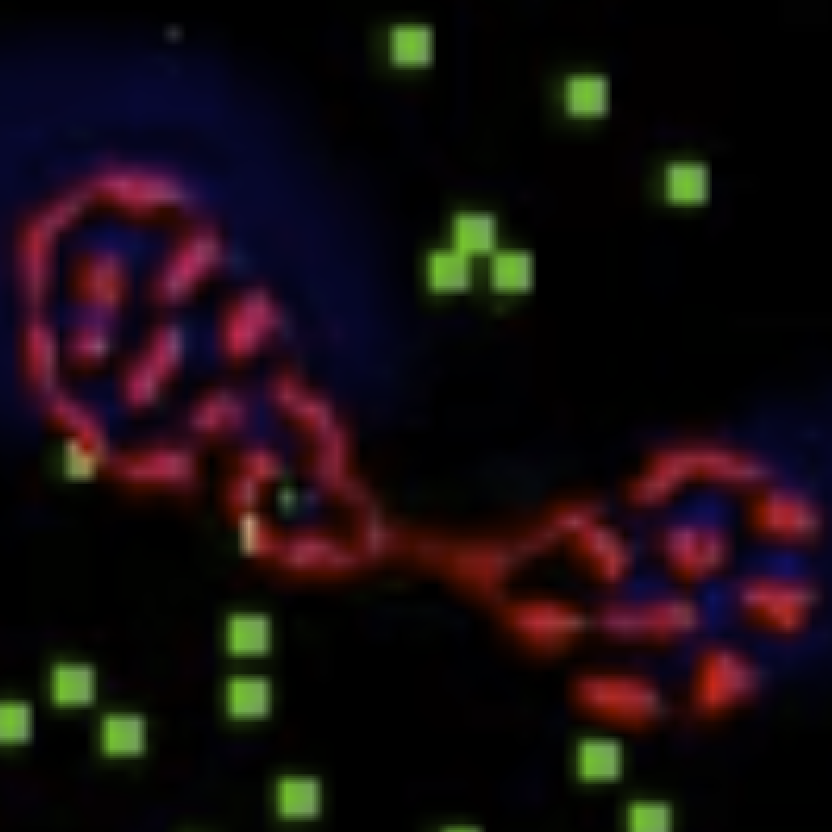}
    \caption{Spontaneous division of an organism into two bodies during the ecology simulation.}
    \label{fig:spltting}
\end{figure}

\begin{figure}[H]
    \centering
    \includegraphics[width=0.6\columnwidth]{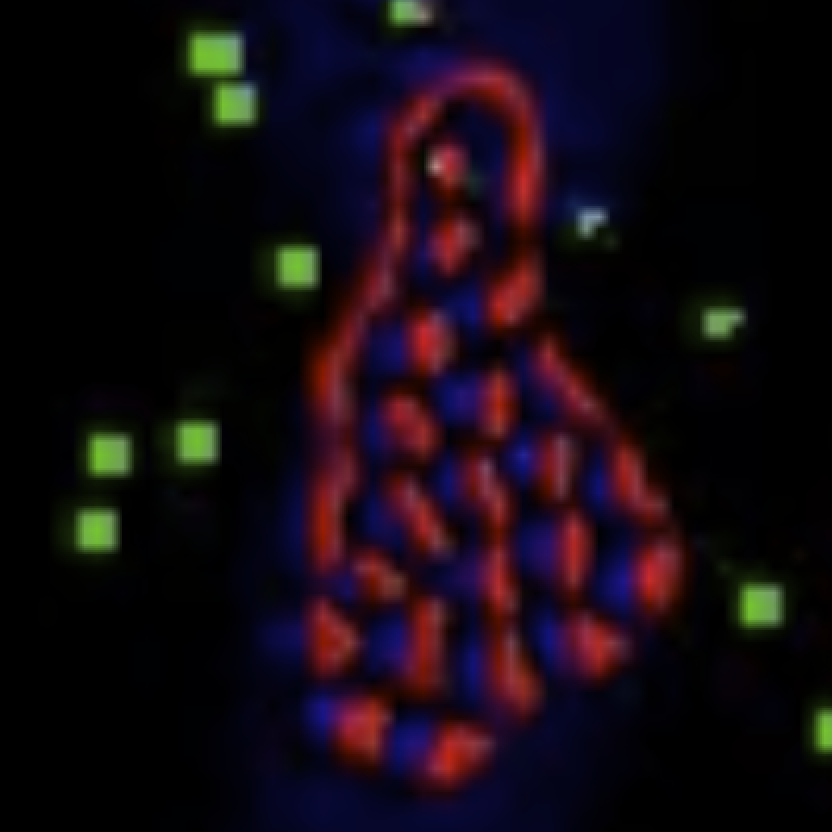}
    \caption{An organism extending a pseudopod-like protrusion towards nearby food.}
    \label{fig:pseudopodia}
\end{figure}

Figures~\ref{fig:spltting} and \ref{fig:pseudopodia} show behaviours that resemble those of amoebae. Because the state space is continuous, the organisms can change shape flexibly, and their localised brains ($W_{grid}$) respond directly to nearby food and mass gradients. After accumulating sufficient mass through foraging, an organism can divide into two, in a manner that resembles amoeboid division. Organisms also extend elongated protrusions towards nearby food, similar to pseudopodia. These comparisons are morphological only and do not imply that the underlying mechanisms are similar.

\subsection{Limitations and Discussion}

Several limitations of the framework should be noted. Initialising the simulation with several organisms frequently destabilised it, probably because overlapping flow vectors produced conflicting sensory inputs to the protobrains of neighbouring organisms. Multi-agent ecologies were therefore obtained through spontaneous splitting of a single organism rather than through manual placement.

The spatial evolution model based on $\mathbf{W}_{\text{grid}}$ is also preliminary. The evolutionary update is applied in a Python loop every 100 steps, so that evolution is not continuous in time. Between updates, the brain weights do not move with the fluid. A dilated mask is used to transfer brains to the region occupied by each organism, but a fragment that moves quickly can leave this region and lose its brain parameters. In addition, each experiment reported here was run with a single random seed and a single initial condition, so that the variability of the results between runs has not yet been quantified.

At a broader level, these results illustrate how complex behavior can emerge from simple rules. Spontaneous amoeboid splitting and pseudopodia formation were not specified when the rules were defined. They arose from the interaction between mass conservation, a simple local brain, and environmental food pressure. This shows that a basic physical substrate can produce complex, life-like survival strategies, which is a central theme of Artificial Life research.

\subsection{Future Directions}

Several extensions are derived from these limitations. Brain weights $\mathbf{W}_{\text{grid}}$ could be advected with mass by reintegration tracking, in the same way as rule parameters, which would make brain inheritance continuous and local and remove the need for periodic update based on trackers. Repeated runs are needed on multiple seeds and food layouts to estimate the variability of the reported effects. Finally, simulations with several founding organisms and regenerating food would allow the long-term evolutionary dynamics of ecology to be studied.

\section{Conclusion}

This study extended the Flow-Lenia model with a spatial neural brain, periodic boundary conditions, organism tracking, and a dynamic food environment, and thereby produced an evolving ecological simulation built on a mass-conserving cellular automaton.

Evolutionary optimization increased directed locomotion from 37.1 to 116.6 pixels of displacement in 20 generations and produced foraging brains that absorbed approximately 60\% of the available food in 300 steps. Streaming memory optimizations made long simulations practical by reducing the maximum memory from 3~GB to approximately 2~MB.

In ecology experiments, the organisms underwent spontaneous division and morphological adaptation that were not specified in the model. These results indicate that this continuous, mass-conserving framework is a suitable platform for studying how simple physical rules can give rise to adaptive, life-like behavior.

\section{Code Availability}

The complete code, all iteration notebooks, and the supplementary simulation videos and images are available in the following GitHub repository:

\begin{center}
  \url{https://github.com/Karthik0042/Neuro-Fluid-Morphogenesis}
\end{center}

\section{Acknowledgements}

The author thanks Prof. Manikandan Narayanan (Indian Institute of Technology Madras) for scientific feedback during the development of this work. The author also thanks the FLOWERS team at the Inria center at the University of Bordeaux for a discussion of the Flow-Lenia codebase, which provided the foundational implementation on which this work was based. The design of neural control was inspired by the BioSim4 project \cite{miller2022biosim4}. Computational resources were provided by Google Colaboratory (A100 and T4 GPU instances). Google's Gemini 3.1 Pro model was used to help write the code. Claude Opus 5.5 and Claude Sonnet 5.5 (Anthropic), Overleaf's AI editor, and Grammarly were used to edit the manuscript for language and clarity. The author checked all AI-assisted content and assumes full responsibility for the work.

\bibliographystyle{plain}
\bibliography{reference}

\end{document}